\documentclass[10pt,twocolumn,letterpaper]{article}
\usepackage{setspace}
\usepackage{multirow}
\usepackage[pagenumbers]{cvpr}

\definecolor{linkblue}{rgb}{0.21,0.49,0.74}
\usepackage[breaklinks,colorlinks,allcolors=linkblue]{hyperref}
\title{ManiOOV: Dual-Sided Manifold Learning for Few-Shot Out-of-Vocabulary Object Detection}
\author{Chenghao Huang\qquad Binyi Su\qquad Shuai Hao\qquad Haiyong Chen\\[5pt]
{\normalsize School of Artificial Intelligence and Data Science, Hebei University of Technology}\\
{\normalsize Tianjin 300401, China}\\[3pt]
{\small\ttfamily huangchenghao2003@gmail.com\quad leo.subinyi@gmail.com}\\
{\small\ttfamily shuaihaopotter@gmail.com\quad haiyong.chen@hebut.edu.cn}}
\hypersetup{pdfauthor={Chenghao Huang, Binyi Su, Shuai Hao, Haiyong Chen},pdftitle={\thetitle}}
\begin{document}
\maketitle
\begin{abstract}
Few-shot out-of-vocabulary object detection (FOOV) aims to recognize
in-vocabulary (IV) objects with limited annotations while rejecting objects beyond a predefined vocabulary. However, the lack of textual and visual priors for OOV concepts leads
to ambiguous IV-OOV boundaries, hindering reliable OOV rejection. To address this challenge, we propose ManiOOV, a dual-sided
manifold learning framework, leveraging textual semantic instability
and visual finite-time stretching for OOV modeling. Specifically, on the textual side, we develop Hairy-Ball Semantic
Mining (HSM), which explores unstable regions of the semantic
manifold formed by IV prompt embeddings, synthesizing pseudo-OOV
prompts to provide textual representations for concepts beyond
the predefined vocabulary.
On the visual side, we propose the Finite-Time Stretching (FTS) for OOV
Proposal Mining, which constructs attribution-induced
gradient-flow fields, quantifies local stretching using the
finite-time Lyapunov exponent (FTLE), and selects high-scoring
proposals as pseudo-OOV samples. Furthermore, the IV-OOV decision boundary is constructed by the proposed Language-Inspired Manifold Loss (LIM), characterizing a manifold-aware separation within the text prompt distribution.
Experiments on the new FOOV benchmark show improved OOV rejection
and strong IV recognition across different few-shot settings. Code will be available.
\end{abstract}    
\section{Introduction}
\label{sec:intro}
\begin{figure}[h]
	\centering
	\includegraphics[width=\linewidth]{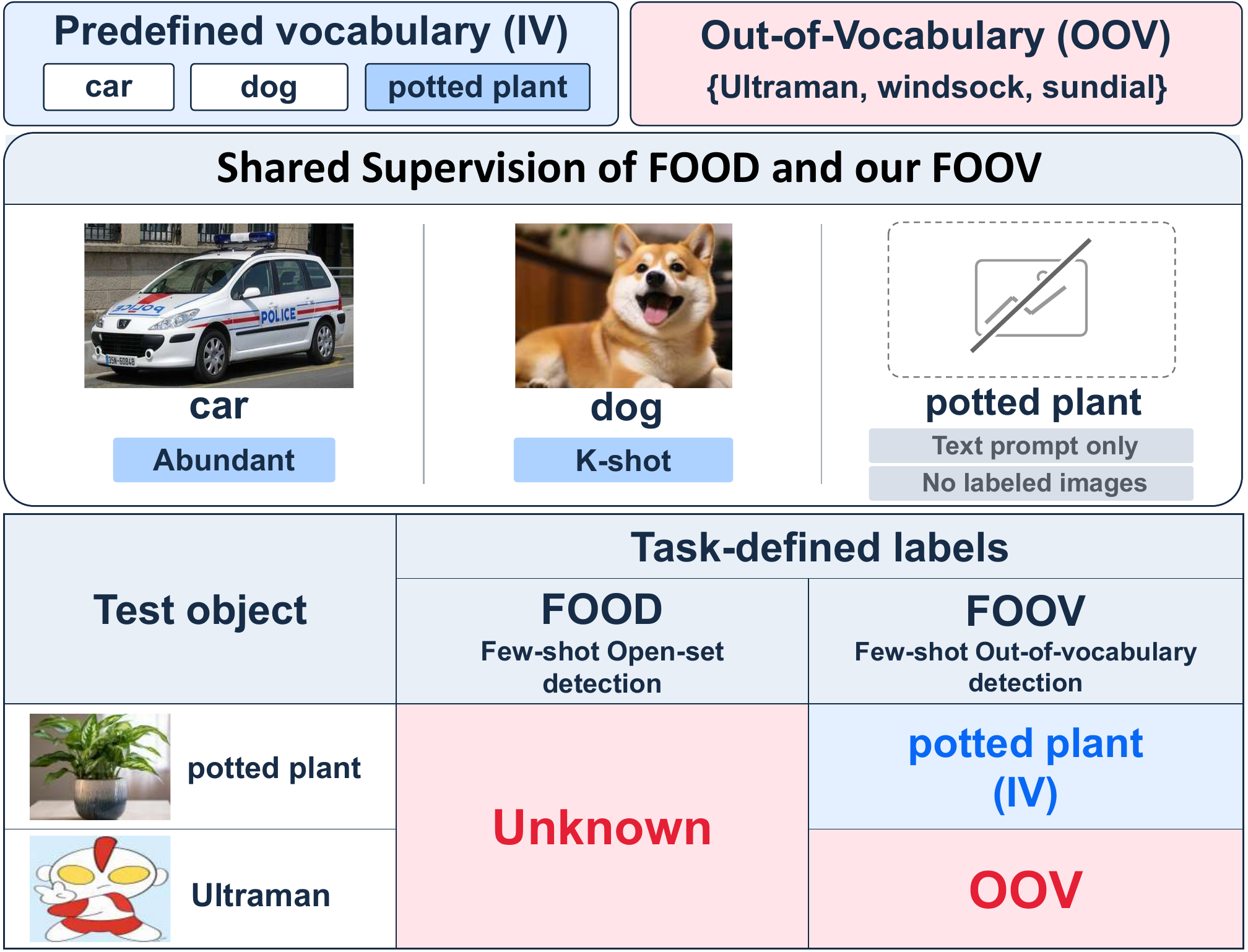}
	\caption{The few-shot open-set object detection (FOOD) task vs the few-shot out-of-vocabulary detection (FOOV) task. FOOD defines unknowns through visual supervision coverage,
whereas FOOV shifts to a language-centric perspective,
defining OOV objects beyond the predefined vocabulary.}\label{fig0}
\end{figure}

Few-shot open-set object detection (FOOD)~\cite{su2023foodv2,su2024food}
has attracted increasing attention, aiming to recognize known objects
with limited annotations while rejecting unknown objects at inference.
With the development of vision-language models (VLMs)~\cite{clip},
recent methods incorporate textual semantics through prompt
learning~\cite{zhou2022coop,miyai2023locoop}, providing additional knowledge
for few-shot recognition and unknown rejection. However, 
objects encountered at inference may belong to categories beyond the predefined
vocabulary, making reliable OOV rejection challenging in real-world scenarios. As illustrated in Fig.~\ref{fig0}, given a predefined vocabulary containing {‘car’, ‘dog’, ‘potted plant’}, the available supervision ranges from abundant labeled instances for ‘car’ to K-shot examples for ‘dog’ and only a textual prompt with no labeled training instances for `potted plant'. Under this setting, previous FOOD \cite{su2024food} defines unknown categories by the absence of labeled training instances, treating both `potted plant' and `Ultraman' as unknown. In contrast, FOOV adopts a vocabulary-based definition of unknowns, where `potted plant' is recognized as an IV category through its textual prompt despite the lack of labeled training images, while `Ultraman' is rejected as OOV because it falls outside the predefined vocabulary. This raises a critical challenge: how can a detector accurately recognize IV objects under limited or text-only supervision while reliably rejecting OOV objects beyond the predefined vocabulary? 

Motivated by this challenge, we formulate the few-shot out-of-vocabulary object detection (FOOV) task, where the IV-OOV boundary is defined by membership in the task vocabulary rather than the availability of labeled training instances for each category. Under this formulation, categories specified by textual prompts remain IV even without labeled training instances, whereas categories absent from the vocabulary are treated as OOV.
Innovatively, FOOV reframes unknown
object detection from an image-centric to a language-centric
perspective, emphasizing explicit vocabulary boundaries. Learning this boundary is challenging
without OOV-specific textual descriptions and visual annotations,
while scarce IV annotations further limit representation learning.
These difficulties motivate joint textual and visual modeling
to strengthen IV-OOV discrimination, improving OOV rejection
while preserving IV recognition.

Specifically, existing models \cite{clip,zhong2022regionclip} lack textual and visual priors for OOV concepts, as these categories are absent from the predefined vocabulary and training annotations. This makes it difficult to characterize concepts beyond vocabulary coverage, leading to unreliable IV-OOV decision boundaries and inaccurate OOV recognition. To address this challenge, we introduce a physics-inspired
perspective for OOV modeling. In this view, IV concepts form
a structured semantic manifold~\cite{lu2022prompt}, whose local instability guides OOV exploration. Inspired by the Hairy Ball Theorem~\cite{milnor1978hairyball},
we propose Hairy-Ball Semantic Mining (HSM) to exploit these
cues for pseudo-OOV prompt synthesis. Concretely, for IV categories, we construct predefined question-answer pairs (Q\&A) for VLMs using prompt templates that incorporate category names, e.g., \texttt{\textbf{Q}: [CLS] What object is present in the region?} and \texttt{\textbf{A}: [CLS] The object is <cls>.}
These templates are further refined through multiple rounds of prompt
standardization with ChatGPT, producing a class-specific IV prompt library.
The generated prompts are encoded by the text encoder and normalized to form a structured hyperspherical semantic manifold. Local semantic variations are then explored under the Hairy-Ball
principle, where regions with unstable semantic directions are
regarded as potential OOV regions. These unstable regions are
further used to synthesize pseudo-OOV prompts beyond the
predefined vocabulary. Additionally, owing to the absence of training images for OOV classes, we extend the manifold-inspired perspective to the
visual side and develop a Finite-Time Stretching (FTS) module
to mine pseudo-OOV image proposals. Unlike existing methods~\cite{du2022vos} that mainly rely on
static output-level uncertainty, FTS provides a dynamic
uncertainty assessment using the finite-time Lyapunov
exponent (FTLE) to quantify stretching induced by internal
attribution-gradient flows, selecting high-scoring proposals
as pseudo-OOV samples.

Although HSM and FTS provide informative pseudo-OOV representations
from semantic and visual spaces, existing OOV optimization strategies \cite{wu2024ced,su2026oovdet} mainly
focus on visual-level regularization and rarely impose explicit constraints
on the textual semantic relationship between IV and OOV concepts. To address this limitation, we introduce a Language-Inspired
Manifold Loss (LIM), which promotes manifold-aware separation
between OOV representations and the IV prompt distribution.
This text-side discrimination principle further guides visual
proposal optimization, enabling discriminative IV-OOV boundary learning.

In summary, the contributions of this paper are three-fold:
\begin{itemize}[noitemsep, topsep=0pt]

\item To the best of our knowledge, we are the first to formulate the challenging FOOV task, establishing a new language-centric paradigm that explicitly models vocabulary boundaries for effective OOV rejection in few-shot settings.

\item We propose a novel OOV detector, termed ManiOOV, which integrates three well-designed modules—HSM, FTS, and LIM—to enable reliable IV-OOV discrimination.

\item We introduce a new FOOV benchmark, where ManiOOV improves $\mathrm{mAP}_N$ and
$AR_{\mathrm{OOV}}$ by up to 60.9\% and 15.1\%, highlighting superior IV recognition and OOV rejection performance.

\end{itemize}
\section{Related Work}
\label{sec:Related Work}
\subsection{Out-of-Vocabulary Detection}

Out-of-vocabulary (OOV) detection originated in speech recognition to identify words outside a predefined vocabulary~\cite{1994oov}. Its extension to visual object detection remains insufficiently explored. Related approaches construct unknown representations for rejection, but do not necessarily model the semantic boundary of a predefined vocabulary. VOS~\cite{du2022vos} synthesizes virtual feature outliers for boundary learning, while NegPrompt~\cite{li2024negprompt} learns negative textual prompts for unknown rejection. APLGOS~\cite{zhang2025aplgos} combines Gaussian outlier synthesis with adaptive prompt learning. More directly related, OOVDet~\cite{su2026oovdet} investigates zero-shot OOV object detection through low-density boundary constraints. 
While these studies advance visual boundary construction, our work further emphasizes delineating the semantic boundary of the predefined vocabulary. The key distinction lies in jointly modeling textual and visual IV-OOV separation, rather than primarily pursuing visual discrimination under few-shot supervision.



\subsection{Few-Shot Open-Set Object Detection}
Scarce annotations and unannotated unknown objects hinder decision boundary learning in the FOOD task, making it difficult to balance unknown rejection with few-shot known-category recognition.
Su et al.~\cite{su2024food} introduce class weight sparsification
and unknown decoupling to mitigate the known-unknown entanglement issue.
FOODv2~\cite{su2023foodv2} further combines evidential uncertainty
with moving weight averaging to improve unknown discrimination.
In the broader open-set detection setting,
OpenDet~\cite{han2022opendet} uses contrastive learning
and unknown probability learning to expand low-density regions.
Wu et al.~\cite{wu2024ced} incorporate prompt learning into FOOD,
combining attribution-gradient-based mining with conditional evidence
decoupling for unknown rejection. In contrast to previous mining paradigms \cite{zhang2025aplgos,su2026oovdet}, our work adopts
a physics-inspired perspective, where the IV-OOV
distinction is interpreted through semantic manifold stability, associating OOV
concepts with unstable semantic regions in manifold space for OOV modeling.

\begin{figure*}[h]
	\centering
	\includegraphics[width=17cm]{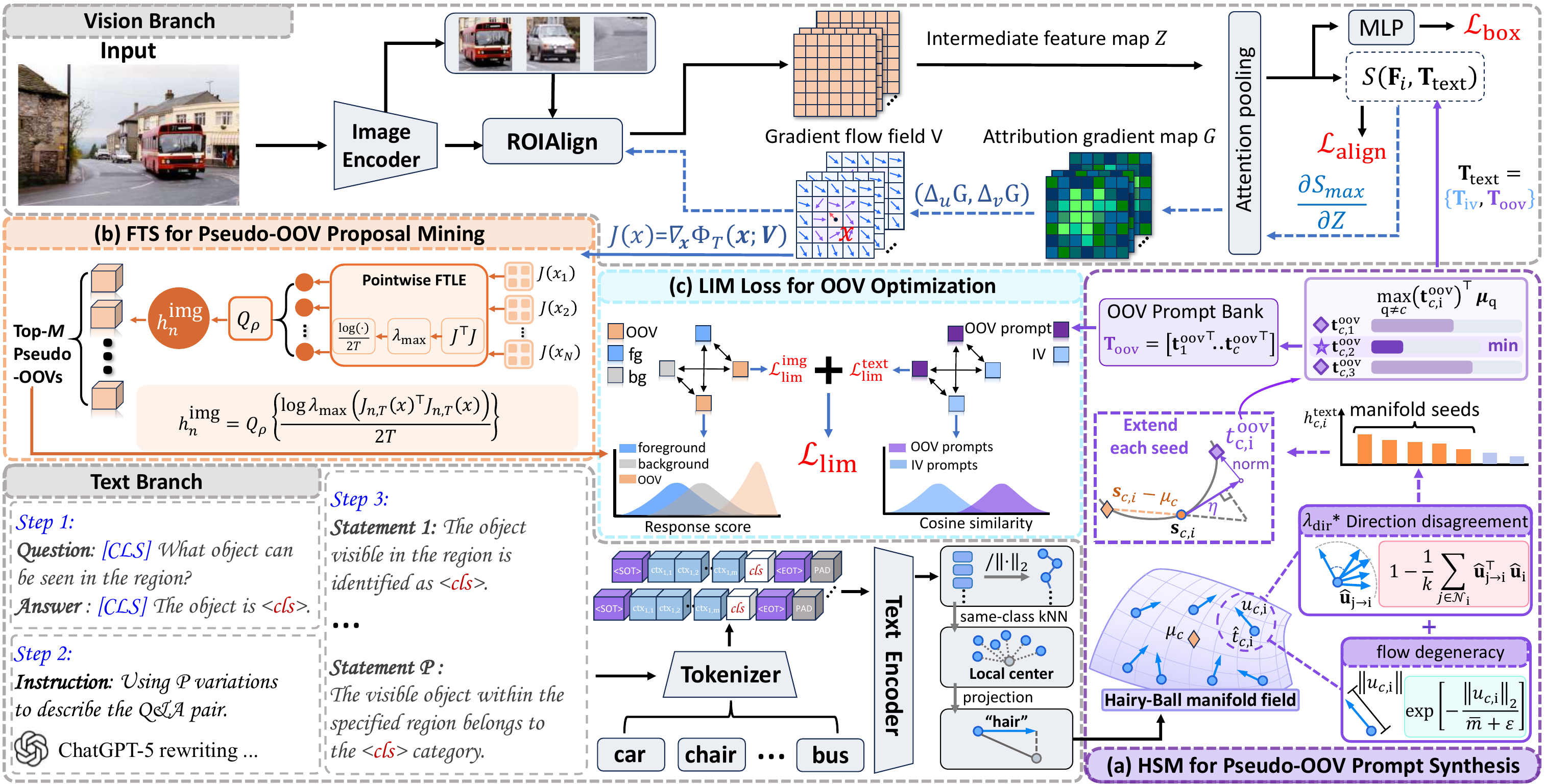}
	\caption{The framework of our ManiOOV for the challenging few-shot out-of-vocabulary object detection task. ManiOOV  is a simple two-stage detector with (a) a Hairy-Ball Semantic Mining module (HSM) for
Pseudo-OOV Prompt Synthesis, (b) a Finite-Time Stretching (FTS) module for Pseudo-OOV Proposal Mining and (c) a Language-Inspired Manifold Loss (LIM) module for OOV Optimization. }\label{fig2}
\end{figure*}

\section{Method}
\label{sec:Method}

We formulate few-shot out-of-vocabulary detection (FOOV)
by drawing on 
FOOD~\cite{su2024food} and out-of-vocabulary
detection~\cite{1994oov}.
Formally, let $\mathcal{V}$ denote a predefined vocabulary
specifying the in-vocabulary category set $\mathcal{C}_{\mathrm{iv}}$,
and let $\mathcal{D}_{\mathrm{train}}=\{(\mathbf{x},\mathbf{y})\}$
denote the annotated training dataset, where $\mathbf{x}$ is an
input image and $\mathbf{y}=\{(c_i,\mathbf{b}_i)\}_{i=1}^{I}$
contains the class label $c_i$ and bounding box $\mathbf{b}_i$
of each annotated object.
The annotated training categories comprise  data-abundant
base classes $\mathcal{C}_{\mathrm{base}}$ and  few-shot
novel classes $\mathcal{C}_{\mathrm{novel}}$, each with $K$ annotated instances.
The IV category set additionally includes text-only categories
$\mathcal{C}_{\mathrm{text}}$, specified by class prompts without
labeled training instances, yielding
$\mathcal{C}_{\mathrm{iv}}
=
\mathcal{C}_{\mathrm{base}}
\cup
\mathcal{C}_{\mathrm{novel}}
\cup
\mathcal{C}_{\mathrm{text}}$,
where the three subsets are pairwise disjoint.
During inference, the model may encounter objects from
out-of-vocabulary categories $\mathcal{C}_{\mathrm{oov}}$, with
$\mathcal{C}_{\mathrm{iv}}\cap\mathcal{C}_{\mathrm{oov}}=\emptyset$.
The objective is to identify IV objects under
the limited supervision while rejecting OOV objects whose categories are absent from $\mathcal{V}$.


\subsection{Baseline Setup}

We set up our baseline with RegionCLIP~\cite{zhong2022regionclip}.
Conventionally, prompt learning aligns proposal features
$\mathbf{F}_i$ with class-specific text embeddings
$\mathbf{T}_j$ through cosine similarity
$S(\mathbf{F}_i,\mathbf{T}_j)$, which defines the
semantic alignment objective:
\begin{equation}
\mathcal{L}_{\mathrm{align}}
=
-\frac{1}{N_r}
\sum_{i=1}^{N_r}
\sum_{j\in\mathcal{C}_{\mathrm{iv}}}
y_{ij}
\log
\frac{
\exp(S_{i,j}/\tau)
}{
\sum_{c\in\mathcal{C}_{\mathrm{iv}}}
\exp(S_{i,c}/\tau)
},
\label{eq:baseline_align_loss}
\end{equation}
where \(N_r\) is the number of sampled proposals, \(\tau\) represents the temperature parameter, and \(y_{ij}\) is the ground-truth indicator indicating whether proposal \(i\) belongs to category \(j\).
Compared with the original RegionCLIP baseline, we propose a Hairy-Ball Semantic Mining (HSM) module for synthesizing textual
representations of OOV concepts, a Finite-Time Stretching (FTS) module for mining pseudo-OOV image proposals, and a Language-Inspired
Manifold Loss (LIM) for jointly optimizing text-image
pseudo-OOV representations, as shown in Fig.~\ref{fig2}.

For IV categories, we leverage ChatGPT to rewrite the predefined category descriptions and generate $P$ diverse prompt variations for each IV category. These prompts are encoded by the text encoder to obtain category-specific prompt embeddings, forming the IV prompt representation \(\mathbf{T}_{\mathrm{iv}}\). However, the predefined vocabulary only contains IV categories and provides no explicit representation for OOV categories. To address this limitation, the proposed method further mines pseudo-OOV textual prompts from the IV prompt space. Specifically, we normalize IV prompt embeddings onto
a textual sphere and synthesize pseudo-OOV prompts
$\mathbf{T}_{\mathrm{oov}}$ from unstable semantic regions through
Hairy-Ball-inspired mining. These prompts are combined with IV
prompts to form
$\mathbf{T}_{\mathrm{text}}
=\{\mathbf{T}_{\mathrm{iv}},\mathbf{T}_{\mathrm{oov}}\}$.

\subsection{Hairy-Ball Semantic Mining for Pseudo-OOV Prompt Synthesis}
\label{sec:text_hairy_ball}
Prior methods~\cite{wu2024ced,tmm2026} primarily focus on visual feature mining, while overlooking explicit textual OOV modeling for the vocabulary-defined IV-OOV decision boundary.
To address this, we propose Hairy-Ball Semantic Mining
(HSM), drawing inspiration from the Hairy Ball
Theorem~\cite{milnor1978hairyball}.
HSM exploits semantic instability in the manifold formed
by IV prompt embeddings, which can guide OOV exploration beyond IV semantic regions, synthesizing pseudo-OOV prompts that complement visual
mining for joint textual and visual IV-OOV separation.

Specifically, the prompt embeddings $\mathbf{T}_c\in\mathbb{R}^{P\times D}$ of each IV
category $c$ are normalized onto the unit hypersphere:
\begin{equation}
\begin{aligned}
\widehat{\mathbf{T}}_c
&=
\operatorname{RowNorm}(\mathbf{T}_c)
=
[\hat{\mathbf{t}}_{c,1}^{\top};
\ldots;
\hat{\mathbf{t}}_{c,P}^{\top}],
\hat{\mathbf{t}}_{c,i}
=
\frac{\mathbf{t}_{c,i}}{\|\mathbf{t}_{c,i}\|_2}.
\end{aligned}
\label{eq:prompt_hypersphere}
\end{equation}
These embeddings are regarded as samples from a class-specific
semantic manifold, with their normalized mean serving as the
class prototype $\boldsymbol{\mu}_c$.

Inspired by the Hairy Ball Theorem, the key
intuition is that a globally consistent directional field cannot be
maintained everywhere on a sphere, suggesting the existence of locally
unstable regions. Accordingly, each IV prompt is associated with a
tangential semantic direction~\cite{singer2011viewing}, regarded as its corresponding ``hair''.
These tangential directions collectively form a semantic Hairy-Ball manifold
structure, providing a structured basis for locating potential OOV
sampling regions.

To construct the semantic ``hair'' at each prompt point, we identify
its $k$ nearest within-class neighbors using the cosine affinity
$\mathbf{S}_c
=\widehat{\mathbf{T}}_c\widehat{\mathbf{T}}_c^{\top}$.
The neighborhood is encoded by a row-normalized adjacency matrix:
\begin{equation}
    [\mathbf{A}_c]_{ij}
    =
    \frac{
        \mathbf{1}
        \left[
            j\in\operatorname{kNN}_{k}^{\cos}
            \left(
                \hat{\mathbf{t}}_{c,i};
                \widehat{\mathbf{T}}_c
            \right)
        \right]
    }{
        \sum_{r\neq i}
        \mathbf{1}
        \left[
            r\in\operatorname{kNN}_{k}^{\cos}
            \left(
                \hat{\mathbf{t}}_{c,i};
                \widehat{\mathbf{T}}_c
            \right)
        \right]
    }.
    \label{eq:prompt_adjacency_matrix}
\end{equation}
Here, $\operatorname{kNN}_{k}^{\cos}$~\cite{von2007knn} returns the indices of the
$k$ nearest prompts within category $c$ according to cosine
similarity, excluding the query prompt itself, with
$1\leq k\leq P-1$. The selected neighbors receive equal weights, defining the local
semantic center
$\bar{\mathbf{t}}_{c,i}
=
\operatorname{Norm}
\bigl(\sum_{j=1}^{P}[\mathbf{A}_c]_{ij}
\hat{\mathbf{t}}_{c,j}\bigr)$.
The displacement toward this center is projected onto the tangent
space of the unit hypersphere at $\hat{\mathbf{t}}_{c,i}$:
\begin{equation}
\begin{aligned}
    \mathbf{u}_{c,i}
    &=
    \left(
        \mathbf{I}_D
        -
        \hat{\mathbf{t}}_{c,i}\hat{\mathbf{t}}_{c,i}^{\top}
    \right)
    \left(
        \bar{\mathbf{t}}_{c,i}
        -
        \hat{\mathbf{t}}_{c,i}
    \right),
    \\
    \mathbf{U}_c
    &=
    [\mathbf{u}_{c,1}^{\top};\ldots;\mathbf{u}_{c,P}^{\top}].
\end{aligned}
\label{eq:tangent_flow_matrix}
\end{equation}
Each $\mathbf{u}_{c,i}$ represents the semantic ``hair'' at
prompt $\hat{\mathbf{t}}_{c,i}$, and their row-wise collection
$\mathbf{U}_c$ forms the discrete Hairy-Ball manifold field
for category $c$.

Given the Hairy-Ball manifold field $\mathbf{U}_c$, we measure
local instability using tangent responses and directional
consistency among within-class neighbors defined by $\mathbf{A}_c$.
To compare directions in a common tangent space, each neighboring
hair $\mathbf{u}_{c,j}$ is approximately transported to the tangent
space at $\hat{\mathbf{t}}_{c,i}$ and normalized, yielding
$\widehat{\mathbf{u}}_{c,j\rightarrow i}$.
The text-side Hairy-Ball instability is then formulated as:
\begin{equation}
\begin{aligned}
h^{\mathrm{text}}_{c,i}
=
&
\underbrace{
\exp
\left[
-\frac{
\sqrt{
\left[
\operatorname{diag}
\left(
\mathbf{U}_{c}\mathbf{U}_{c}^{\top}
\right)
\right]_{i}
}
}{
\frac{1}{P}
\sum_{\ell=1}^{P}
\sqrt{
\left[
\operatorname{diag}
\left(
\mathbf{U}_{c}\mathbf{U}_{c}^{\top}
\right)
\right]_{\ell}
}
+\epsilon
}
\right]
}_{\text{semantic flow degeneracy}}
\\[1mm]
&\hspace{-1.0em}
+
\lambda_{\mathrm{dir}}
\underbrace{
\left[
1-
\sum_{j=1}^{P}
[\mathbf{A}_{c}]_{ij}
\,
\widehat{\mathbf{u}}_{c,j\rightarrow i}^{\top}
\widehat{\mathbf{u}}_{c,i}
\right]
}_{\text{local directional disagreement}} .
\end{aligned}
\label{eq:text_hairy_score}
\end{equation}
where $\widehat{\mathbf{u}}_{c,i}
=
\operatorname{Norm}(\mathbf{u}_{c,i})$,
The first term captures semantic flow degeneracy through
weak tangent responses, while the second measures
directional disagreement between each hair and its
transported neighbors. Together, they quantify
semantic instability to rank IV prompts, with
high-scoring prompts serving as manifold seeds
for subsequent outward exploration.

To explore potential OOV regions beyond IV semantic
boundaries, we extend these seeds outward along
the manifold.
For each seed ${\mathbf{s}}_{c,i}$, the displacement
$\boldsymbol{\beta}=\mathbf{s}_{c,i}-\boldsymbol{\mu}_c$ is projected onto
the tangent space of the unit hypersphere and normalized
to obtain an outward direction.
The seed is then extended along this direction with step size
$\eta$ and renormalized, yielding a pseudo-OOV candidate
$\mathbf{t}_{c,i}^{\mathrm{oov}}$.

To enhance semantic separation from competing categories,
we select the candidate with the lowest worst-case
prototype similarity for OOV representation:
\begin{equation}
    \mathbf{t}_c^{\mathrm{oov}}
    =
    \underset{\mathbf{t}_{c,i}^{\mathrm{oov}}}{\arg\min}
    \;
    \max_{q\neq c}
    \left(
        \mathbf{t}_{c,i}^{\mathrm{oov}}
    \right)^{\top}
    \boldsymbol{\mu}_q.
    \label{eq:text_source_aware_selection}
\end{equation}
The selected prompts are collected into the textual OOV bank
$\mathbf{T}_{\mathrm{oov}}
=
[(\mathbf{t}_c^{\mathrm{oov}})^{\top}]_{c\in\mathcal{C}_{\mathrm{iv}}}$,
providing explicit OOV representations for subsequent
IV-OOV discrimination.

\subsection{Finite-Time Stretching for Pseudo-OOV Proposal Mining}
The absence of real OOV images during training hinders reliable
IV-OOV boundary construction.
Prior methods~\cite{wu2024ced,su2024food} mainly mine
high-uncertainty pseudo-unknown samples using logit-based
metrics, providing a static assessment of prediction uncertainty.
Motivated by attribution-based
interpretability~\cite{su2026oovdet} and finite-time flow
analysis~\cite{ali2007lagrangian}, we propose
Finite-Time Stretching (FTS), a dynamic uncertainty
assessment approach  for pseudo-OOV
proposal mining. Specifically, FTS constructs attribution-induced
gradient-flow fields within proposals and quantifies their
finite-time stretching using the finite-time Lyapunov exponent
(FTLE)~\cite{storm2024finite}. High-scoring proposals are
selected as pseudo-OOV samples to refine the IV-OOV boundary.



The attribution map is obtained by averaging the
absolute gradients of $S_{\max,n}$ with respect to
the intermediate feature map $\mathbf{Z}$:
\begin{equation}
    \mathbf{G}_n(u,v)
    =
    \frac{1}{C_f}
    \sum_{d=1}^{C_f}
    \left|
        \frac{
            \partial S_{\max,n}
        }{
            \partial \mathbf{Z}_d(u,v)
        }
    \right|.
    \label{eq:image_gradient_response}
\end{equation}
Here, $\mathbf{F}_n$, $\mathbf{Z}$, $C_f$, and $(u,v)$
denote the proposal feature, intermediate feature map,
channel count, and spatial location, respectively, $n$ indexes the RoI proposals.

The internal gradient-flow field is derived from $\mathbf{G}_n$
via horizontal and vertical finite differences:
\begin{equation}
\mathbf{V}_{n}(u,v)=
\left[
\begin{array}{l}
\mathbf{v}^{x}_{n}(u,v)
=
\mathbf{G}_{n}(u,v+1)-\mathbf{G}_{n}(u,v),
\\[1mm]
\mathbf{v}^{y}_{n}(u,v)
=
\mathbf{G}_{n}(u+1,v)-\mathbf{G}_{n}(u,v)
\end{array}
\right].
\label{eq:image_gradient_flow}
\end{equation}
The resulting field captures spatial variations in $\mathbf{G}_n$
for subsequent FTLE-based proposal scoring.

Given the gradient-flow field $\mathbf{V}_n$, we describe its
finite-time evolution~\cite{ali2007lagrangian} through the spatial flow map:
\begin{equation}
    \Phi_{n,T}(\mathbf{x}_0)
    =
    \mathbf{x}_0
    +
    \int_0^T
    \mathbf{V}_n
    \left(
        \Phi_{n,t}(\mathbf{x}_0)
    \right)
    \,\mathrm{d}t.
    \label{eq:image_flow_integration}
\end{equation}
Here, $\mathbf{x}_0$ denotes the initial spatial location,
and $T>0$ is the integration interval.
To quantify local relative stretching, we introduce symmetric
perturbations $\mathbf{x}_0\pm\delta\mathbf{e}_k$, where
$\mathbf{e}_k$ denotes the coordinate basis vector for
$k\in\{1,2\}$ and $\delta$ is the perturbation size.
The flow-map Jacobian
$\mathbf{J}_{n,T}(\mathbf{x}_0)
=\partial\Phi_{n,T}(\mathbf{x}_0)/\partial\mathbf{x}_0$
is then estimated by central differences, yielding the
deformation tensor
$\mathbf{C}_{n,T}(\mathbf{x}_0)
=\mathbf{J}_{n,T}^{\top}\mathbf{J}_{n,T}$,
which characterizes relative deformation for
subsequent FTLE scoring.

Based on the deformation tensor $\mathbf{C}_{n,T}(\mathbf{x}_0)$,
we aggregate the spatial FTLE using a quantile parameter~\cite{sagrista2020visual}
$\rho\in(0,1)$ to obtain the proposal-level score:
\begin{equation}
\begin{aligned}
    h_n^{\mathrm{img}}
    &=
    Q_{\rho}
    \Biggl(
        \Biggl\{
        \frac{1}{2T}
        \log
        \Biggl[
            \frac{
                \operatorname{tr}(\mathbf{C}_{n,T})
            }{2}
    \\
    &\quad+
            \frac{
                \sqrt{
                    \bigl[\operatorname{tr}(\mathbf{C}_{n,T})\bigr]^2
                    -
                    4\det(\mathbf{C}_{n,T})
                }
            }{2}
        \Biggr]
        \Biggr\}_{\mathbf{x}_0\in\Omega_n^{\mathrm{valid}}}
    \Biggr)
\end{aligned}
\label{eq:image_hairy_score}
\end{equation}
Here, $\operatorname{tr}(\cdot)$ and $\det(\cdot)$ denote the
trace and determinant, respectively, and the spatial dependence
of $\mathbf{C}_{n,T}$ is omitted for brevity.
$Q_{\rho}$ computes the $\rho$-quantile of FTLE values over
valid spatial samples $\Omega_n^{\mathrm{valid}}$.
The parameter $\rho$ controls the aggregation level, with larger
values emphasizing stronger finite-time stretching responses.
Finally, valid proposals are ranked by $h_n^{\mathrm{img}}$,
and the top-$M$ proposals are selected as pseudo-OOVs.

\subsection{Language-Inspired Manifold Loss for OOV Optimization}

Previous methods~\cite{su2026oovdet,wan2025out} mainly focus on visual-side regularization for OOV
optimization, while explicit constraints on textual OOV representations
remain under-explored. To address this limitation, a
Language-Inspired Manifold Loss (LIM) is proposed to enforce
manifold-aware IV-OOV separation over the textual prompt distribution,
with the same principle further extended to visual
pseudo-OOV proposals. Specifically, the text-side and image-side
objectives are denoted by
$\mathcal{L}_{\mathrm{lim}}^{\mathrm{text}}$ and
$\mathcal{L}_{\mathrm{lim}}^{\mathrm{img}}$, respectively,
with the overall loss defined as
$\mathcal{L}_{\mathrm{lim}}
=\mathcal{L}_{\mathrm{lim}}^{\mathrm{text}}
+\mathcal{L}_{\mathrm{lim}}^{\mathrm{img}}$, which can refine the
IV-OOV decision boundary for reliable OOV rejection.

\paragraph{a) Text-side IV-OOV Optimization.}
The pseudo-OOV prompts synthesized by HSM provide
semantic references for OOV optimization.
To enhance their separation from IV categories
while preserving their initial semantic structure,
we introduce a manifold-aware objective:
\begin{equation}
\begin{aligned}
\mathcal{L}_{\mathrm{lim}}^{\mathrm{text}}
&=\frac{1}{|\mathcal{C}_{\mathrm{iv}}|}
\sum_{c\in\mathcal{C}_{\mathrm{iv}}}
\Bigl\{
\lambda_g
\bigl[
\cos r-
(\widetilde{\mathbf{t}}_c^{\mathrm{oov}})^\top
\mathbf{t}_c^{\mathrm{oov}}
\bigr]_+^2
\\
&\quad+
\tau_t\log\!\Bigl[
1+\mathbb{E}_{m,j}
\exp\!\left(
\frac{
(\widetilde{\mathbf{t}}_c^{\mathrm{oov}})^\top
\hat{\mathbf{t}}_{m,j}-\kappa
}{\tau_t}
\right)
\Bigr]
\Bigr\}.
\end{aligned}
\label{eq:text_iv_oov_loss}
\end{equation}
Here, $\mathbf{t}_c^{\mathrm{oov}}$ denotes the fixed
pseudo-OOV prompt generated by HSM, while
$\widetilde{\mathbf{t}}_c^{\mathrm{oov}}$ is its
learnable counterpart.
The first term penalizes angular deviations beyond
$r$, while the second suppresses semantic overlap
with IV prompts.
$\mathbb{E}_{m,j}$ averages uniformly over IV prompts,
and $\kappa$ and $\tau_t$ denote the separation
threshold and temperature, respectively.

\paragraph{b) Image-side IV-OOV Discrimination.}
Inspired by the text-side IV-OOV discrimination objective,
the same principle is extended to foreground, background,
and pseudo-OOV proposals through response-margin and
hard-negative constraints.
The image-side objective is formulated as:
\begin{equation}
\begin{aligned}
\mathcal{L}_{\mathrm{lim}}^{\mathrm{img}}
&=\sum_{n\in\mathcal{R}}\omega_n
\Bigl\{
\lambda_v[m_n+\bar{z}_n^{-}-z_n^{+}]_+^2
\\
&\quad+\beta\tau_v\log\!\Bigl[
1+\mathbb{E}_{j\in\mathcal{N}_n}
\exp\!\left(
\frac{z_{n,j}^{-}-z_n^{+}}{\tau_v}
\right)
\Bigr]\Bigr\}.
\end{aligned}
\label{eq:image_iv_oov_loss}
\end{equation}
Here, $\mathcal{R}$ denotes the set of foreground,
background, and pseudo-OOV proposals.
$z_n^{+}$ denotes the target response,
while $\mathcal{N}_n$ contains hard-negative class indices.
$z_{n,j}^{-}$ and $\bar{z}_n^{-}$ denote individual
and aggregated competing responses, respectively.
The parameters $\omega_n$ and $m_n$ control proposal
weighting and separation margins, while
$\lambda_v$, $\beta$, and $\tau_v$ regulate
optimization strength.

\subsection{Training Objective}

The overall training loss is defined as:
\begin{equation}
\begin{aligned}
    \mathcal{L}
    =
    \mathcal{L}_{\mathrm{align}}
    +
    \mathcal{L}_{\mathrm{box}}
    +
    \lambda_{\mathrm{lim}}\mathcal{L}_{\mathrm{lim}}
\end{aligned}
\label{eq:overall_training_loss}
\end{equation}
where $\mathcal{L}_{\mathrm{box}}$ denotes the bounding-box regression
loss. $\lambda_{\mathrm{lim}}$ controls the contribution of the proposed
OOV objective.

\begin{table*}[t]
\centering

\begingroup
\footnotesize
\setlength{\tabcolsep}{4pt}
\renewcommand{\arraystretch}{1.10}

\begin{tabular*}{\textwidth}{@{\extracolsep{\fill}}lcccccc@{}}
\toprule
 & \multicolumn{3}{c}{1-shot}
 & \multicolumn{3}{c}{3-shot} \\
\cmidrule(lr){2-4}\cmidrule(lr){5-7}

Method
 & $mAP_{\mathrm{IV}} / mAP_N \uparrow$
 & $R_{\mathrm{OOV}} / AR_{\mathrm{OOV}} \uparrow$
 & $AOSE \downarrow$
 & $mAP_{\mathrm{IV}} / mAP_N \uparrow$
 & $R_{\mathrm{OOV}} / AR_{\mathrm{OOV}} \uparrow$
 & $AOSE \downarrow$ \\
\midrule

\textbf{PROSER}~\cite{zhou2021learning}
 & 41.54 / 8.36
 & 31.01 / 15.23
 & 982.60
 & 42.98 / 15.05
 & 32.86 / 16.17
 & 1019.70 \\

\textbf{OPENDET}~\cite{han2022opendet}
 & 43.37 / 8.17
 & 32.85 / 17.22
 & 859.60
 & 46.22 / 13.89
 & 30.42 / 15.75
 & 928.50 \\

\textbf{FOOD}~\cite{su2024food}
 & 43.86 / 9.12
 & 43.55 / 23.48
 & 588.60
 & 48.38 / 16.83
 & 43.92 / 23.59
 & 877.00 \\

\textbf{FOODv2}~\cite{su2023foodv2}
 & 45.72 / 11.26
 & 59.73 / 30.19
 & --
 & 47.90 / 17.86
 & 60.98 / 32.07
 & -- \\

\textbf{CED-FOOD}~\cite{wu2024ced}
 & \underline{52.04} / \underline{21.58}
 & \underline{79.97} / 38.11
 & \underline{447.60}
 & \underline{53.82} / \underline{32.01}
 & \textbf{80.25} / 39.43
 & \underline{439.20} \\

\textbf{OOVDet}~\cite{su2026oovdet}
 & 49.99 / 19.76
 & 72.02 / \underline{39.46}
 & 601.00
 & 47.75 / 22.72
 & 72.02 / \underline{39.96}
 & 924.00 \\

\textbf{Ours}
 & \textbf{52.74} / \textbf{34.73}
 & \textbf{80.27} / \textbf{42.71}
 & \textbf{376.50}
 & \textbf{56.58} / \textbf{39.75}
 & \underline{79.95} / \textbf{42.42}
 & \textbf{364.00} \\

\midrule[0.8pt]
 & \multicolumn{3}{c}{5-shot}
 & \multicolumn{3}{c}{10-shot} \\
\cmidrule(lr){2-4}\cmidrule(lr){5-7}

Method
 & $mAP_{\mathrm{IV}} / mAP_N \uparrow$
 & $R_{\mathrm{OOV}} / AR_{\mathrm{OOV}} \uparrow$
 & $AOSE \downarrow$
 & $mAP_{\mathrm{IV}} / mAP_N \uparrow$
 & $R_{\mathrm{OOV}} / AR_{\mathrm{OOV}} \uparrow$
 & $AOSE \downarrow$ \\
\midrule

\textbf{PROSER}~\cite{zhou2021learning}
 & 45.22 / 21.07
 & 32.57 / 16.36
 & 1007.50
 & 47.24 / 24.83
 & 33.51 / 18.12
 & 945.70 \\

\textbf{OPENDET}~\cite{han2022opendet}
 & 47.56 / 18.24
 & 32.13 / 16.72
 & 1021.30
 & 50.87 / 24.84
 & 37.21 / 18.75
 & 1009.40 \\

\textbf{FOOD}~\cite{su2024food}
 & 51.25 / 23.10
 & 44.95 / 23.61
 & 902.00
 & 58.93 / 29.24
 & 47.88 / 24.76
 & 875.20 \\

\textbf{FOODv2}~\cite{su2023foodv2}
 & 53.43 / 27.31
 & 62.22 / 33.89
 & --
 & 57.24 / 31.73
 & 62.24 / 32.20
 & -- \\

\textbf{CED-FOOD}~\cite{wu2024ced}
 & \underline{53.95} / \underline{37.67}
 & \textbf{81.25} / \underline{40.34}
 & \underline{492.20}
 & \underline{59.04} / \underline{43.28}
 & \underline{79.57} / 39.86
 & \underline{567.30} \\

\textbf{OOVDet}~\cite{su2026oovdet}
 & 48.92 / 24.77
 & 70.54 / 39.66
 & 801.00
 & 48.68 / 30.47
 & 73.44 / \underline{40.79}
 & 843.00 \\

\textbf{Ours}
 & \textbf{57.90} / \textbf{43.19}
 & \underline{80.06} / \textbf{43.14}
 & \textbf{454.25}
 & \textbf{60.65} / \textbf{46.75}
 & \textbf{80.27} / \textbf{43.22}
 & \textbf{543.00} \\

\bottomrule
\end{tabular*}
\endgroup

\caption{
Results of FOOV on FOOV-VOC.
\textbf{Bold} and \underline{underlined} values indicate the best
and second-best results, respectively.
}
\label{tab:voc10_5_5_results}
\end{table*}

\begin{table*}[t]
\centering

\begingroup
\footnotesize
\setlength{\tabcolsep}{4pt}
\renewcommand{\arraystretch}{1.10}

\begin{tabular*}{\textwidth}{@{\extracolsep{\fill}}lcccccc@{}}
\toprule
 & \multicolumn{3}{c}{1-shot}
 & \multicolumn{3}{c}{5-shot} \\
\cmidrule(lr){2-4}\cmidrule(lr){5-7}

Method
 & $mAP_{\mathrm{IV}} / mAP_N \uparrow$
 & $R_{\mathrm{OOV}} / AR_{\mathrm{OOV}} \uparrow$
 & $AOSE \downarrow$
 & $mAP_{\mathrm{IV}} / mAP_N \uparrow$
 & $R_{\mathrm{OOV}} / AR_{\mathrm{OOV}} \uparrow$
 & $AOSE \downarrow$ \\
\midrule

\textbf{PROSER}~\cite{zhou2021learning}
 & 14.57 / 2.14
 & 7.28 / 4.27
 & 916.30
 & 16.77 / 7.28
 & 9.49 / 4.56
 & 1055.70 \\

\textbf{OPENDET}~\cite{han2022opendet}
 & 16.09 / 2.23
 & 7.59 / 3.07
 & 670.90
 & 17.16 / 6.52
 & 10.79 / 5.41
 & 1176.90 \\

\textbf{FOOD}~\cite{su2024food}
 & 15.43 / 2.26
 & 16.04 / 7.20
 & \underline{485.00}
 & 18.27 / 6.72
 & 20.02 / 9.45
 & 847.00 \\

\textbf{FOODv2}~\cite{su2023foodv2}
 & 18.27 / 4.53
 & 30.84 / 14.58
 & --
 & 19.18 / 11.83
 & 31.92 / 15.35
 & -- \\

\textbf{CED-FOOD}~\cite{wu2024ced}
 & 20.48 / 5.21
 & 39.22 / 17.47
 & 627.70
 & 22.20 / 14.51
 & 40.36 / 17.85
 & 792.90 \\

\textbf{OOVDet}~\cite{su2026oovdet}
 & \underline{24.30} / \underline{17.08}
 & \underline{40.20} / \underline{18.51}
 & 650.00
 & \underline{22.70} / \underline{17.22}
 & \underline{40.84} / \underline{19.56}
 & \underline{577.00} \\

\textbf{Ours}
 & \textbf{24.97} / \textbf{18.09}
 & \textbf{43.06} / \textbf{21.31}
 & \textbf{396.00}
 & \textbf{24.77} / \textbf{18.68}
 & \textbf{43.05} / \textbf{21.24}
 & \textbf{411.00} \\

\midrule[0.8pt]
 & \multicolumn{3}{c}{10-shot}
 & \multicolumn{3}{c}{30-shot} \\
\cmidrule(lr){2-4}\cmidrule(lr){5-7}

Method
 & $mAP_{\mathrm{IV}} / mAP_N \uparrow$
 & $R_{\mathrm{OOV}} / AR_{\mathrm{OOV}} \uparrow$
 & $AOSE \downarrow$
 & $mAP_{\mathrm{IV}} / mAP_N \uparrow$
 & $R_{\mathrm{OOV}} / AR_{\mathrm{OOV}} \uparrow$
 & $AOSE \downarrow$ \\
\midrule

\textbf{PROSER}~\cite{zhou2021learning}
 & 17.00 / 8.81
 & 11.02 / 4.74
 & 1090.00
 & 22.43 / 15.10
 & 12.85 / 6.17
 & 1492.60 \\

\textbf{OPENDET}~\cite{han2022opendet}
 & 19.23 / 8.54
 & 14.02 / 6.19
 & 1390.50
 & 23.85 / 14.21
 & 18.07 / 8.65
 & 1768.00 \\

\textbf{FOOD}~\cite{su2024food}
 & 20.24 / 9.85
 & 21.59 / 9.42
 & 1078.30
 & 24.10 / 14.33
 & 23.17 / 12.15
 & 1472.00 \\

\textbf{FOODv2}~\cite{su2023foodv2}
 & 22.54 / 14.75
 & 32.78 / 16.85
 & --
 & 24.12 / 17.72
 & 35.73 / 17.29
 & -- \\

\textbf{CED-FOOD}~\cite{wu2024ced}
 & \underline{24.20} / \underline{17.27}
 & 39.21 / 18.20
 & 842.40
 & 25.66 / \underline{21.72}
 & 40.21 / 17.46
 & 1327.30 \\

\textbf{OOVDet}~\cite{su2026oovdet}
 & 23.07 / 16.97
 & \underline{40.73} / \underline{19.51}
 & \underline{507.00}
 & \underline{27.78} / 14.06
 & \underline{40.94} / \underline{20.00}
 & \underline{971.00} \\

\textbf{Ours}
 & \textbf{25.90} / \textbf{19.55}
 & \textbf{43.21} / \textbf{21.29}
 & \textbf{447.00}
 & \textbf{28.96} / \textbf{24.33}
 & \textbf{42.87} / \textbf{21.14}
 & \textbf{659.40} \\

\bottomrule
\end{tabular*}
\endgroup

\caption{
Results of FOOV on FOOV-COCO.
\textbf{Bold} and \underline{underlined} values indicate the best
and second-best results, respectively.
}
\label{tab:voc_coco_results}
\end{table*}

\begin{table*}[t]
\centering
\begingroup
\scriptsize
\setlength{\tabcolsep}{2pt}
\renewcommand{\arraystretch}{0.95}
\setlength{\aboverulesep}{0.2ex}
\setlength{\belowrulesep}{0.3ex}

\begin{tabular*}{\textwidth}
{@{\extracolsep{\fill}}llccc@{}}
\toprule
Prompt Strategy
& \hspace*{-8pt}Backbone + Text emb. dim\hspace*{6pt}
& $mAP_{\mathrm{IV}} / mAP_N \uparrow$
& $R_{\mathrm{OOV}} / AR_{\mathrm{OOV}} \uparrow$
& $AOSE \downarrow$ \\
\midrule

``a region of a'' + \textless{}cls\textgreater{}
& \multirow{3}{*}{RN50+dim=1024}
& 56.35 / 44.98
& 79.43 / 41.99
& 606.00 \\

Common prompt variations~\cite{zhong2022regionclip}
&
& 60.03 / 46.69
& 80.21 / 42.85
& 595.00 \\

ChatGPT standardized Q\&A pairs (Ours)
&
& \textbf{60.65 / 46.75}
& \textbf{80.27 / 43.22}
& \textbf{543.00} \\
\midrule

``a region of a'' + \textless{}cls\textgreater{}
& \multirow{3}{*}{RN50x4+dim=640}
& 64.04 / 52.08
& 80.40 / 43.58
& 364.00 \\

Common prompt variations~\cite{zhong2022regionclip}
&
& 64.61 / 50.27
& 81.37 / 44.22
& 347.00 \\

ChatGPT standardized Q\&A pairs (Ours)
&
& \textbf{66.52 / 55.11}
& \textbf{81.75} / \textbf{45.41}
& \textbf{288.00} \\

\bottomrule
\end{tabular*}
\endgroup

\caption{Ablation studies for prompt strategies on FOOV-VOC.}
\label{table-oov}
\end{table*}

\begin{figure*}[h]
	\centering
	\includegraphics[width=17cm]{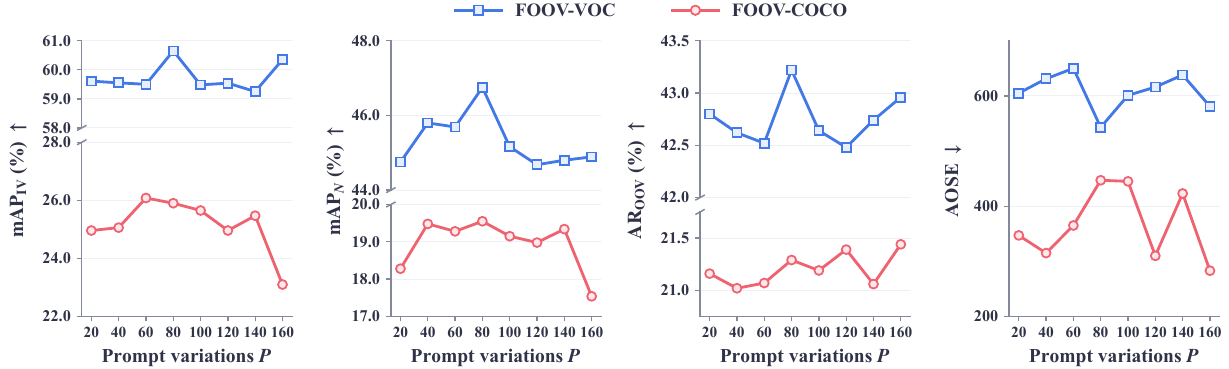}
	\caption{Effect of prompt count $P$ on FOOV-VOC and FOOV-COCO.
Broken axes omit gaps between metric ranges.}
	\label{fig-P}
\end{figure*}

\section{Experiments}
\label{sec:Experiments}

\subsection{Experimental Details}

\textbf{Datasets.}
We evaluate FOOV on six datasets. As illustrated in Fig.~\ref{fig0}, FOOV-VOC~\cite{VOC,su2023foodv2,wu2024ced} partitions PASCAL VOC categories into IV (base, novel, and text-only) and OOV classes, while FOOV-COCO~\cite{COCO,su2023foodv2,wu2024ced} extends this setting to COCO. Cross-domain generalization is further assessed
qualitatively on ObstacleTrack~\cite{ObstacleTrack},
RoadAnomaly~\cite{road}, MVTec-Anomaly~\cite{mvtec},
and ADE-OoD~\cite{ADE-OoD}.

\textbf{Evaluation Metrics.}
We use \textbf{mean average precision (mAP)} to evaluate IV detection, reporting $\mathrm{mAP}_{\mathrm{IV}}$ for all IV categories and $\mathrm{mAP}_{N}$ for novel categories. For OOV detection, \textbf{recall ($R_{\mathrm{OOV}}$)} measures the proportion of correctly detected OOV objects, while \textbf{average recall ($AR_{\mathrm{OOV}}$)} evaluates recall across different IoU thresholds. Additionally, \textbf{Absolute Open-Set Error (AOSE)}~\cite{miller2018dropout} counts OOV objects misclassified as IV categories, reflecting IV--OOV confusion. Higher mAP and recall values and lower AOSE indicate better detection performance.

\textbf{Implementation Details.}
We adopt RegionCLIP with a ResNet50 backbone, an ImageNet-pretrained
offline RPN, and a CC3M-pretrained transformer text encoder
\cite{zhong2022regionclip}. Unlike CoOp~\cite{zhou2022coop},
the prompt learner and text encoder are frozen, with IV text
embeddings precomputed as fixed semantic prototypes.
Training uses four RTX 3090 GPUs, a batch size of 4, and SGD
with an initial learning rate of $5\times10^{-4}$.
The base-category model is trained for 120k iterations,
with learning rate decay at 80k and no warm-up.

\begin{figure*}[h]
	\centering
	\includegraphics[width=17cm]{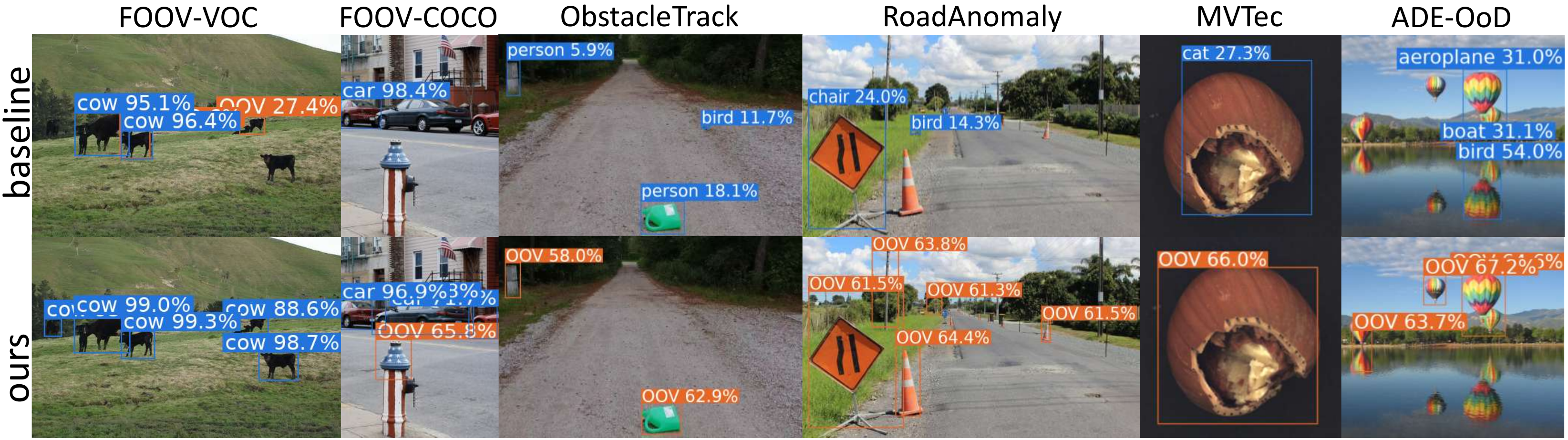}
	\caption{The visualized results on  FOOV-VOC, FOOV-COCO and diverse real-world datasets.}
	\label{total_result}
\end{figure*}

\begin{table}[t]
\centering
\begingroup
\footnotesize
\setlength{\tabcolsep}{1.5pt}
\renewcommand{\arraystretch}{1.10}

\resizebox{0.94\columnwidth}{!}{%
\begin{tabular}{@{}cccc|cccc@{}}
\toprule
$\mathcal{L}_{\mathrm{lim}}^{\mathrm{text}}$
& $\mathcal{L}_{\mathrm{lim}}^{\mathrm{img}}$
& HSM
& FTS
& $\mathrm{AOSE}\downarrow$
& $\mathrm{mAP}_{\mathrm{IV}}\uparrow$
& $R_{\mathrm{OOV}}\uparrow$
& $\mathrm{AR}_{\mathrm{OOV}}\uparrow$ \\
\midrule

$\checkmark$
&
& $\checkmark$
& $\checkmark$
& 784.00 & 60.02 & 79.05 & 41.95 \\

&
$\checkmark$
& $\checkmark$
& $\checkmark$
& 610.00 & 59.05 & 79.34 & 42.12 \\

&
&
$\checkmark$
& $\checkmark$
& 687.00 & 60.59 & 79.56 & 43.13 \\

$\checkmark$
& $\checkmark$
& $\checkmark$
&
& 583.00 & 56.13 & 80.13 & 42.64 \\

$\checkmark$
& $\checkmark$
&
& $\checkmark$
& 576.00 & 60.50 & 79.75 & 42.37 \\

$\checkmark$
& $\checkmark$
&
&
& 554.00 & 58.06 & 79.88 & 42.54 \\

$\checkmark$
& $\checkmark$
& $\checkmark$
& $\checkmark$
& \textbf{543.00}
& \textbf{60.65}
& \textbf{80.27}
& \textbf{43.22} \\

\bottomrule
\end{tabular}%
}
\endgroup

\caption{
Ablation study of the proposed components.
}
\label{tab:component_ablation}
\end{table}

\subsection{Main Results}
\paragraph{Results on FOOV-VOC.}
Table~\ref{tab:voc10_5_5_results} shows that ManiOOV leads in
$\mathrm{mAP}_{\mathrm{IV}}$, $\mathrm{mAP}_N$,
$AR_{\mathrm{OOV}}$, and AOSE across all shot settings.
Against the best baselines, $\mathrm{mAP}_N$ improves
by 13.15/7.74 points under 1-/3-shot, indicating stronger
novel-category recognition with limited supervision.
$AR_{\mathrm{OOV}}$ increases by 2.43--3.25 points.
Despite slightly lower $R_{\mathrm{OOV}}$ under 3-/5-shot,
ManiOOV consistently reduces AOSE, but the 10-shot
reduction is marginal.

\paragraph{Results on FOOV-COCO.}
As shown in Table~\ref{tab:voc_coco_results}, ManiOOV achieves
the best results across five metrics and shot settings.
Under 30-shot, it improves
$\mathrm{mAP}_{\mathrm{IV}}/\mathrm{mAP}_N$ by 1.18/2.61 points
and $R_{\mathrm{OOV}}/AR_{\mathrm{OOV}}$ by 1.93/1.14 points
over the strongest corresponding baselines.
AOSE decreases from 971.00 to 659.40, a reduction of 32.09\%.
These results demonstrate joint improvements in IV
detection, OOV rejection, and suppression of OOV-to-IV errors.

\subsection{Ablation Study}

\paragraph{Effect of Prompt Variations.}

Fig.~\ref{fig-P} shows non-monotonic trends with $P$.
On FOOV-VOC, the plotted $P=80$ setting achieves the highest
$\mathrm{mAP}_{\mathrm{IV}}$ ($60.65\%$) and $\mathrm{mAP}_N$
($46.75\%$), with the lowest AOSE (543.00). At $P=100$,
mAP scores drop to $59.48\%$ and $45.16\%$, and
AOSE rises to 601. On FOOV-COCO, $\mathrm{mAP}_{\mathrm{IV}}$
peaks at $P=60$ ($26.08\%$), and $\mathrm{mAP}_N$ peaks
at $P=80$ ($19.55\%$). Compared with the $P=80$ point,
the point labeled $P=160$ has lower AOSE (283 vs.\ 447)
and lower $\mathrm{mAP}_N$ ($17.54\%$ vs.\ $19.55\%$).
These trends show dataset-dependent trade-offs between IV
recognition and OOV errors.

\paragraph{Ablation studies for prompt strategies.}

As shown in Table~\ref{table-oov}, standardized Q\&A prompts
achieve the best results across both backbones.
Compared with common prompt variations, they improve
$mAP_{\mathrm{IV}}$ by 0.62 points and reduce AOSE by 52
with RN50. With RN50x4, the gains reach 1.91 and 4.84 points
in $mAP_{\mathrm{IV}}$ and $mAP_N$, respectively, while
AOSE decreases from 347 to 288.
These results suggest that structured semantic context
benefits IV recognition and OOV rejection, with larger
improvements for RN50x4.

\begin{table}[t]
\centering
\small
\setlength{\tabcolsep}{3pt}
\resizebox{\columnwidth}{!}{%
\begin{tabular}{@{}lcccc@{}}
\toprule
Method
& $\mathrm{mAP}_{\mathrm{IV}}\uparrow$
& $\mathrm{mAP}_N\uparrow$
& $R_{\mathrm{OOV}}\uparrow$
& $AR_{\mathrm{OOV}}\uparrow$ \\
\midrule
Energy~\cite{su2024food}
& 58.00 & 45.68 & 79.24 & 41.49 \\
Entropy~\cite{han2022opendet}
& 57.22 & 43.89 & 79.37 & 41.91 \\
Gradient Magnitude~\cite{wu2024ced}
& 58.28 & 45.68 & 79.11 & 42.14 \\
DGA~\cite{su2026oovdet}
& 58.15 & 45.34 & 79.75 & 42.24 \\
FTS (Ours)
& \textbf{60.65} & \textbf{46.75} & \textbf{80.27} & \textbf{43.22} \\
\bottomrule
\end{tabular}}
\caption{Proposal scoring results on FOOV-VOC.}
\label{tab:proposal_scoring_comparison}
\end{table}

\paragraph{Component Ablation.}
Table~\ref{tab:component_ablation} shows that the full model
performs best across all four metrics.
Joint LIM optimization reduces AOSE from 687 to 543
while preserving IV accuracy.
Removing FTS reduces $mAP_{\mathrm{IV}}$ by 4.52 points,
whereas removing HSM decreases $AR_{\mathrm{OOV}}$
by 0.85 points, suggesting complementary contributions
from discrimination and pseudo-OOV generation.

\paragraph{Effect of Proposal Scoring Strategies.}
Table~\ref{tab:proposal_scoring_comparison} compares FTS with static
scores derived from logits or attribution gradients. FTS measures
how nearby trajectories separate over time in the attribution-induced
flow. Compared with the strongest static baseline for each metric,
FTS improves $\mathrm{mAP}_{\mathrm{IV}}$, $\mathrm{mAP}_N$,
$R_{\mathrm{OOV}}$, and $AR_{\mathrm{OOV}}$
by 2.37, 1.07, 0.52, and 0.98 points, respectively.

\begin{figure}[h]
	\centering
	\includegraphics[width=6cm]{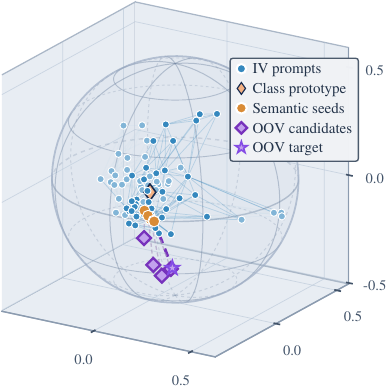}
	\caption{Visualization of HSM-based pseudo-OOV synthesis on the latent semantic manifold field.}
	\label{fig-density}
\end{figure}

\paragraph{Effect of HSM.}
Fig.~\ref{fig-density} visualizes the pseudo-OOV synthesis based on HSM in a three-dimensional projection of the latent semantic manifold field. Starting from selected semantic seeds (orange),
HSM generates pseudo-OOV candidates (purple diamonds)
toward less populated semantic regions beyond the IV prompts (blue). The selected target (purple star)
shows improved semantic separation while retaining
its association with the source category.

\subsection{Visualization of OOV Detection Results}

Fig.~\ref{total_result} shows qualitative results on
FOOV-VOC, FOOV-COCO, and real-world datasets, including
ObstacleTrack, ADE-OoD, MVTec Anomaly, and RoadAnomaly.
While the baseline misclassifies OOV objects as IV
categories with high confidence, ManiOOV detects more OOV
regions while preserving IV recognition, demonstrating better
IV--OOV discrimination and cross-domain generalization.

\section{Conclusion}
\label{sec:conclusion}
This paper studies few-shot out-of-vocabulary object detection, an underexplored yet critical problem in open-world object detection,
which requires robust IV recognition under limited supervision
while rejecting objects beyond the predefined vocabulary.
We propose \emph{ManiOOV}, a dual-sided manifold learning framework
integrating HSM, FTS, and LIM to explore semantic instability
and finite-time visual stretching, and language-inspired manifold constraint for IV-OOV boundary optimization.
Experiments on
more complex benchmarks with severe domain shifts demonstrate its effectiveness
in few-shot recognition and OOV rejection in real-world scenes.
Overall, this work takes a critical step toward open-world
detection under few-shot OOV settings and highlights the value
of OOV-aware modeling for boundary construction.

\section*{LLM Usage Statement}

We used ChatGPT (OpenAI) to generate and standardize
class-specific in-vocabulary prompt variations from
predefined question--answer templates, as described
in the method section. These prompts were encoded
by the frozen text encoder to construct the
in-vocabulary prompt library used in our framework.
ChatGPT was also consulted for feedback on the
manuscript and assistance in drafting this statement.
The authors take full responsibility for the final
manuscript, including its technical claims,
methodology, and experimental results.
{
    \small
    \bibliographystyle{ieeenat_fullname}
    \bibliography{main}
}

\end{document}